\documentclass[10pt,journal,compsoc]{IEEEtran}

\usepackage{amsmath,amssymb,amsfonts}
\usepackage{graphicx}
\usepackage{booktabs}
\usepackage{array}
\usepackage{placeins}
\usepackage{multirow}
\usepackage{xcolor}
\usepackage{xspace}
\usepackage{algorithm}
\usepackage{algorithmic}
\ifCLASSOPTIONcompsoc
  \usepackage[nocompress]{cite}
\else
  \usepackage{cite}
\fi
\usepackage[colorlinks=true,linkcolor=blue!60!black,citecolor=blue!60!black,urlcolor=blue!60!black]{hyperref}
\usepackage[capitalize,noabbrev]{cleveref}
\usepackage{comment}
\crefname{figure}{Fig.}{Figs.}
\Crefname{figure}{Fig.}{Figs.}
\crefname{table}{\mbox{TABLE}}{\mbox{TABLES}}
\Crefname{table}{\mbox{TABLE}}{\mbox{TABLES}}

\newcommand{\twoline}[2]{\begin{tabular}[c]{@{}l@{}}#1\\#2\end{tabular}}
\newcommand{\compacttable}{\renewcommand{\arraystretch}{0.95}\setlength{\aboverulesep}{0.3ex}\setlength{\belowrulesep}{0.55ex}}

\begin{document}

\title{Diagnosing and Repairing Output Degeneration\\in Video Large Language Models}

\author{Yuxin~Cao,
        Wei~Song\IEEEauthorrefmark{1},
        Xuefei~Yin,
        and~Jin~Song~Dong\IEEEauthorrefmark{1}%
\IEEEcompsocitemizethanks{\IEEEcompsocthanksitem Yuxin Cao and Jin Song Dong are with the School of Computing, National University of Singapore, Singapore.\protect\\
Emails: yuxincao@u.nus.edu, dcsdjs@nus.edu.sg.
\IEEEcompsocthanksitem Wei Song and Xuefei Yin are with the School of Information and Communication Technology, Griffith University, Australia.\protect\\
Emails: w.song@griffith.edu.au, x.yin@griffith.edu.au.
\IEEEcompsocthanksitem \IEEEauthorrefmark{1}Wei Song and Jin Song Dong are the corresponding authors.}}

\IEEEtitleabstractindextext{%
\begin{abstract}
Video large language models (VideoLLMs) often produce empty, truncated, garbled, or looping responses that semantic benchmarks miss. We show that these failures have two origins. Contract faults arise when the deployed configuration departs from what a checkpoint was trained for. We trace the degenerate outputs of LLaVA-NeXT-Video to a position overflow in its released inference script and show that half precision makes Molmo2 emit only exclamation marks. Intrinsic loops persist in every model under a corrected configuration, and an attention probe on three VideoLLMs finds that a copied token attends to the frames of the token that it copies, which we call temporal pointer regression. We propose coverage-guided re-grounding (CGR), a training-free decoding method that penalizes the extension of repeated spans, shifts attention toward the least covered frames, and checks each completed sentence for restatement. On 13 mainstream VideoLLMs and 1,000 videos, CGR lowers the loop rate from 13\% to 0.02\% and the share of restated sentences from 12.0\% to 1.2\% while maintaining caption-grounded question-answering accuracy comparable to greedy decoding. This work enables deployers to diagnose and repair degenerate outputs before they reach users, which makes VideoLLMs more dependable and trustworthy in real-world deployment.
\end{abstract}

}

\maketitle
\IEEEdisplaynontitleabstractindextext
\IEEEpeerreviewmaketitle

\IEEEraisesectionheading{\section{Introduction}\label{sec:intro}}
\begin{figure*}[t]
\centering
\includegraphics[width=\textwidth]{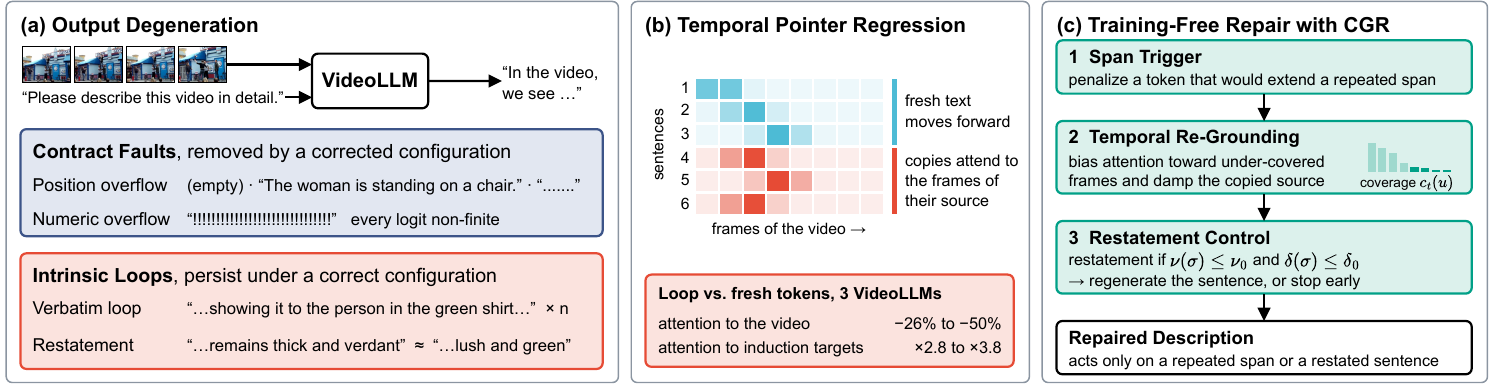}
\caption{Overview of this work. (a) VideoLLM outputs degenerate through contract faults and intrinsic loops, with example outputs. (b) Copied tokens attend to the frames of their source tokens, drawn from our probe statistics. (c) CGR acts only on a repeated span or a restated sentence.}
\label{fig:overview}
\end{figure*}

\IEEEPARstart{V}{ideo} large language models (VideoLLMs)~\cite{liu2023llava,maaz2024videochatgpt,zhang2025llavavideo,bai2025qwen25vl} are now deployed to describe surveillance footage, summarize recordings for people with visual impairments, and caption video at scale. In each of these settings, a response that is empty, cut short, flooded with punctuation, or caught in a loop is a dependability failure that is easy to miss. Semantic accuracy alone does not capture output failures such as empty, truncated, garbled, or repetitive responses, and multiple-choice accuracy barely moves when a model repeats itself, although repetition is widespread across VideoLLMs~\cite{cao2026videostf}. The same visible failure can also require different remedies, since a repetition loop can come from an incorrect deployment configuration, which correcting it removes, or from the model itself, in which case it persists after the configuration is corrected.

A violation of the inference contract occurs when the deployed configuration departs from the conditions for which the checkpoint was trained. We show that the empty, short, and garbled outputs of LLaVA-NeXT-Video-7B all come from one such fault. Its visual tokens overflow the 4,096 positions of its language model because the released inference script never applies the positional interpolation that it computes, and the place where the overflow occurs is associated with the form of the failure. We call the visual tokens together with the text of the prompt the input sequence of the language model. Empty, short, and garbled responses appear once the input sequence overflows before decoding, and a response that crosses the limit during decoding falls into a loop in 83\% and 75\% of the cases on the two checkpoints. Restoring the intended interpolation removes the empty, short, and garbled outputs and brings the loop rate back close to its level below the limit. A second audit shows that a single flag of the inference script, a time instruction, changes the loop rate of two other checkpoints in opposite directions, and a third finds that Molmo2 loaded in half precision overflows numerically and answers every video with a string of exclamation marks. Contract faults are therefore real and severe, but they are properties of a deployment, they are specific to a model, and they are repaired by correcting the configuration.

Other loops are intrinsic, and they remain in every model that we evaluate once every contract is corrected, from rare in recent models to most outputs in others. An attention probe on three VideoLLMs replays each response under teacher forcing and shows what the decoder attends to inside a verbatim loop. Loop tokens place less attention on the video and more on the earlier text of the response, they attend strongly to the positions that a copying circuit uses, and a copied token spreads its visual attention over the frames much as the token that it copies did. We call this similarity of frame profiles temporal pointer regression, and the probe establishes it as an association with verbatim copying in all three models.

These findings lead to coverage-guided re-grounding (CGR), a training-free decoding method that repairs loops by shifting the attention of the decoder toward the frames that the response has covered least, and \Cref{fig:overview} gives an overview. CGR penalizes every candidate token that would extend a repeated span of the response, steers the attention of the tokens that follow a copy toward the least covered frames, and independently checks every completed sentence for restatement, discarding and re-grounding it, or ending the response once a repair fails or the repair budget is spent. CGR changes greedy decoding only on a repeated span or a restated sentence, and it applies unchanged to every model that we test.

We evaluate CGR on 13 mainstream VideoLLMs and 1,000 videos drawn from public video-language datasets~\cite{zhang2025llavavideo,xiao2021nextqa,yu2019activitynetqa,zhang2024llava-hound}, against greedy decoding, a repetition penalty, and DRY~\cite{weidmann2026dry}. CGR lowers the average loop rate from 13\% to 0.02\%, removes every output that exhausts the token budget, and lowers the share of restated sentences from 12.0\% to 1.2\%, the lowest of the four methods. It keeps the descriptions at their length and produces more distinct words than DRY on every model, while its caption-grounded QA accuracy is comparable to that of greedy decoding and its share of unsupported sentences is the lowest of all. Our contributions are as follows.
\begin{itemize}
\item We separate contract faults from intrinsic loops and trace the empty, short, garbled, and looping outputs of LLaVA-NeXT-Video to one position overflow, whose location is linked to the form of failure.
\item We find on three VideoLLMs that copied tokens attend to the frames of their source tokens, an association with verbatim loops that we call temporal pointer regression, the basis of our repair.
\item We propose CGR, which combines a span trigger, coverage-guided re-grounding, and sentence-level restatement control and changes greedy decoding only on repeated spans or restated sentences.
\item On 13 mainstream VideoLLMs, CGR nearly removes verbatim loops and most restated sentences while keeping the descriptions at their length and their grounding close to that of greedy decoding.
\end{itemize}

\section{Related Work}\label{sec:related}

\subsection{Degeneration in Text Generation}
Maximization-based decoding produces bland and repetitive text because the probability of a phrase grows each time it is repeated~\cite{holtzman2020curious}, and this self-reinforcement is strongest for sentences that were likely to begin with~\cite{xu2022learning}. Repetition has been traced to repetition already present in the training data~\cite{li2023repetition} and to neurons of the multilayer perceptron layers whose activation rises once a loop starts~\cite{hiraoka2025repetition}. It plausibly involves the copying heads that drive in-context learning~\cite{olsson2022induction}, and at least one form of repetition has been argued to be a default behavior that appears when the relevant context cannot be retrieved~\cite{mahaut2025repetitions}. Induction heads have been found to dominate the output logits during repetition~\cite{wang2025induction}, suppressing shallow residual-stream coordinates has been used to cut loops in vision-language models~\cite{zhang2026uncovering}, and the first tokens of a loop decide whether it persists~\cite{lee2026focus}. The standard remedies against repetition all operate on individual tokens. The multiplicative repetition penalty~\cite{keskar2019ctrl} lowers the logit of every token that has already been generated, unlikelihood training~\cite{welleck2020neural} penalizes such tokens during training, contrastive search~\cite{su2022contrastive} penalizes candidates whose hidden states resemble the context, and look-back decoding~\cite{xu2023lookback} removes tokens when the current distribution comes close to an earlier one. These remedies treat every earlier token as equally suspect, while a video description must reuse the names of its people and objects.

\subsection{Decoding Interventions for Multimodal Models}
Training-free decoders for vision-language models mostly target hallucination. Visual contrastive decoding subtracts the logits obtained from a corrupted image~\cite{leng2024vcd}, M3ID amplifies tokens with high mutual information with the image as reliance on it fades during generation~\cite{favero2024m3id}, and PAI scales up attention to image tokens in selected layers~\cite{liu2024pai}. OPERA detects an over-trust pattern in self-attention and backtracks to reselect a token~\cite{huang2024opera}, which is the closest precedent for the sentence repair that we use. SEASON contrasts a video with temporally homogenized versions of it to reduce temporal hallucination~\cite{wu2026season}, and benchmarks such as VideoHallucer~\cite{wang2024videohallucer} and EventHallusion~\cite{zhang2024eventhallusion} measure hallucination in VideoLLMs, but none of them targets repetition. Attention sinks absorb a large share of attention in language models~\cite{xiao2024streaming} and multimodal models~\cite{kang2025sink}, so a raw share of attention to visual tokens is a confounded measure of how much a model looks at its input. Coverage models in neural machine translation track how much attention each source position has received and use it to curb repeated translation of the same source words~\cite{tu2016coverage}, and our re-grounding step can be viewed as a training-free, temporal analog of that idea applied to the frames of a video.

\subsection{Degeneration in VideoLLMs}
VideoSTF~\cite{cao2026videostf} measures output repetition across 10 VideoLLMs and finds that a repetition penalty lowers repetition only at the cost of grounding. It also reports that attention to visual tokens decays at the same rate in looping and benign outputs. We revisit that observation and measure where in the video the attention goes, instead of how much of it reaches the video. Context extension by positional interpolation~\cite{chen2023pi}, which YaRN refined~\cite{peng2024yarn}, is behind the configuration fault that we diagnose in \cref{sec:contract}.

\subsection{Security and Reliability of Video Models}
Video recognition models are vulnerable to adversarial perturbations~\cite{wei2019sparse,li2019stealthy,jiang2019blackbox,pony2021flickering,cao2023stylefool,cao2024logostylefool,tang2026querylogo}, and defenses either detect~\cite{xiao2019advit,song2025vidtoken} or correct~\cite{lo2022defending,song2024secvid} adversarial videos. VideoLLMs inherit these weaknesses. Adversarial frames can make them produce misleading or extremely brief captions~\cite{liu2025protecting}, and attacks crafted on image-based models transfer to them~\cite{huang2026transferability}. Their frame sampling can be poisoned~\cite{cao2025poisoning} and can sway whether they defer to a user's claim~\cite{cao2026caved}, and harmful videos lead them to give unsafe answers or stay silent about the harm~\cite{liu2025videosafetybench,cao2026failures}. Output degeneration differs from these threats since it needs no adversary and arises during ordinary inference with an unmodified video.

\section{Taxonomy of Output Degeneration}\label{sec:taxonomy}
We use the term \textit{output degeneration} for a response that fails as text, independently of whether its content is faithful to the video. We define five forms of degeneration from the failures that occur in our experiments, and \Cref{tab:taxonomy} lists them with their origin and the models that show them. We select their thresholds empirically, so that each marks a clear failure of a detailed description. We call a response \emph{empty} when it contains no word, whether or not it exhausts the token budget, and \emph{short} when it contains 1--30 words and ends before the token budget is exhausted, since every prompt asks for a detailed description and 30 words amount to about two sentences. We call a response \emph{garbled} when it consists mostly of punctuation or bracket characters, with less than 30\% alphanumeric characters, a share far below that of ordinary prose, where most characters are letters. A response contains a \emph{verbatim loop} when it repeats a span of at least 12 words that already occurred in it, and we choose this length to exceed the set phrases that a description may reuse, such as ``in the background of the video'', so that a loop requires a repeated clause. A \emph{restatement} is a sentence whose LaBSE~\cite{feng2022labse} embedding has a cosine similarity of at least 0.8 with an earlier sentence of the response. We set this threshold high so that it counts exact repeats and close paraphrases, at the cost of missing looser restatements.

\begin{table}[t]
\centering
\caption{Forms of output degeneration and their origin.}
\label{tab:taxonomy}
\footnotesize
\compacttable
\setlength{\tabcolsep}{3pt}
\begin{tabular}{>{\raggedright\arraybackslash}p{1.9cm}>{\raggedright\arraybackslash}p{2.7cm}>{\raggedright\arraybackslash}p{3.5cm}}
\toprule
Form & Origin & Observed on \\
\midrule
Empty & Input overflow, truncation & LLaVA-NeXT-Video-7B, DPO \\
Short & Input overflow, truncation & LLaVA-NeXT-Video-7B, DPO \\
Garbled & Deep input overflow, float16 overflow & LLaVA-NeXT-Video-7B, Molmo2-8B in float16 \\
Verbatim loop & Decoding overflow, intrinsic & All 13 models \\
Restatement & Intrinsic & All 13 models \\
\bottomrule
\end{tabular}
\end{table}

\begin{table*}[t]
\centering
\caption{Example outputs for each form of degeneration.}
\label{tab:examples}
\footnotesize
\compacttable
\setlength{\tabcolsep}{4pt}
\begin{tabular}{>{\raggedright\arraybackslash}p{2.0cm}>{\raggedright\arraybackslash}p{4.3cm}>{\raggedright\arraybackslash}p{10.6cm}}
\toprule
Form & Model and setting & Output (excerpt) \\
\midrule
Empty & LLaVA-NeXT-Video-7B, 32 frames & \emph{(no token before the end of the sequence)} \\
Short & LLaVA-NeXT-Video-7B, 29 frames & ``The woman is standing on a chair.'' \\
Garbled & LLaVA-NeXT-Video-7B, 48 frames & \texttt{.............} followed by more dots and ``and and and and and and and and\ldots{}'' \\
Garbled & Molmo2-8B, float16 & \texttt{!!!!!!!!!!!!!!!!!!!!} for all 1,024 tokens \\
Verbatim loop & LLaVA-NeXT-Video-7B, 28 frames & ``\ldots{}reactions's re's re's re's re's re's re's re's re's\ldots{}'' \\
Repaired & LLaVA-NeXT-Video-7B, 32 frames, interpolation & ``In the video, we see a group of people gathered outside a building, with one person standing on the shoulders of another. The person on top is holding\ldots{}'' \\
\midrule
Verbatim loop & LLaVA-OneVision-7B, greedy decoding & ``\ldots{}The person in the white shirt is holding a small toy and showing it to the person in the green shirt, who is holding a larger toy. The person in the green shirt is also holding a small toy and appears to be showing it to the person in the white shirt. The person in the white shirt is holding a small toy and showing it\ldots{}'' A span of 435 words repeats until the budget of 1,024 tokens is exhausted. \\
Repaired & LLaVA-OneVision-7B, CGR & ``\ldots{}showing it to the person in the green shirt, who is holding a blue and green toy. The person in the green shirt is focused on the toy, while the person in the white shirt interacts with a red and white toy. The background is filled with more toys and boxes\ldots{}'' The response ends after 178 words. \\
\midrule
Restatement & Molmo2-8B, greedy decoding & ``The forest remains thick and verdant, with the road continuing to bend right\ldots{}'' and later ``The forest remains lush and green, with trees and bushes lining both sides of the path.'' The same response also says ``The image is somewhat blurry\ldots{}'' and later ``The image is slightly blurry\ldots{}'' \\
\bottomrule
\end{tabular}
\end{table*}

\Cref{tab:examples} shows example outputs of every form, and Appendix~\ref{app:examples} gives complete examples for several models. The first three forms appear only when a contract is violated, and \cref{sec:contract} shows that all of them, together with looping responses, follow from a single position overflow, while a numeric overflow produces a garbled flood of punctuation on its own. The last two forms remain after every contract is corrected. Under greedy decoding, the loop rate ranges from 0.4\% to 59\% of the responses of the 13 evaluated VideoLLMs, and the share of restated sentences ranges from 0.4\% to 44.9\%. For each form, we report its rate over a set of responses, namely the empty, short, and garbled rates, the loop rate, the share of responses that exhaust the token budget, which we call the cap rate, and the share of restated sentences, which we count among all the sentences of a response that have at least one earlier sentence to restate. Every rate, share, and accuracy is given in \%, and every length and count of distinct words in words.

\section{Contract Faults}\label{sec:contract}

\subsection{Position Overflow in LLaVA-NeXT-Video}
LLaVA-NeXT-Video-7B and its DPO variant are built on Vicuna-7B~\cite{chiang2023vicuna}, whose rotary position embedding~\cite{su2024roformer} was trained for 4,096 positions. Each sampled frame contributes 144 visual tokens after average pooling with stride 2, so 28 frames already bring the input sequence close to that limit. The official inference script anticipates this with a scaling factor for linear positional interpolation~\cite{chen2023pi}, computed from the frame count, but it applies the factor only when the string ``vicuna'' occurs in the checkpoint's configured path, which no released checkpoint satisfies. The script also overrides the maximum sequence length of the software stack, raising it from 4,096 to 8,192 tokens, so every input sequence beyond 4,096 tokens reaches the language model at positions unseen in training. Without the length override, the stack instead truncates the input sequence at 4,096 tokens, which removes the instruction and the assistant turn that follow the video. We run both models in float16, the precision of the official script, on the 1,000 test videos (see details in \cref{sec:setup}) at every frame count from 16 to 48 in three settings, namely the default configuration, the same configuration with the intended interpolation restored, and the same configuration without the length override.

\subsection{Overflow Location and Failure Form}
\begin{figure}[t]
\centering
\includegraphics[width=\columnwidth]{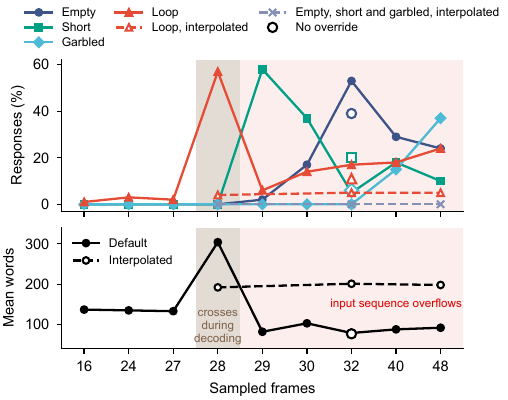}
\caption{Position overflow in LLaVA-NeXT-Video-7B.}
\label{fig:overflow}
\end{figure}

\Cref{fig:overflow} shows that the default configuration produces empty, short, garbled, and verbatim-loop outputs from a single cause, and that the form depends on the frame count in a regular way. Up to 27 frames, the outputs are normal, but at 28 frames, where no input sequence exceeds 4,096 tokens, the loop rate jumps from 2\% to 57\% and the mean length more than doubles. From 29 frames on, the share of input sequences beyond the limit stays at 61\% (shorter videos are sampled at one frame per second and receive fewer frames), and empty and short outputs appear. Short outputs are the most common form at 29 and 30 frames and empty outputs at 32 and 40 frames, while garbled outputs, made of strings of brackets and punctuation, appear at 40 frames and become the most common form at 48 frames. A garbled response also counts as empty or short when it meets their definitions, while the empty and short rates never overlap, so the three rates can add up to more than the share of failed responses. Restoring the intended interpolation, with the precision still float16, removes the empty, short, and garbled outputs at every frame count that we test and brings the loop rate back to 4\%--5\%, close to the 1\%--3\% at normal frame counts. The no-override configuration, which truncates the input sequence, is no remedy either, since the truncated sequence loses its instruction and leaves 39\% of the outputs empty and 20\% short, so over half of them fail.

The loops at 28 frames show that the input sequence and the response share the position budget. At that setting, 69\% of the responses grow long enough to cross position 4,096 while being decoded, and 83\% of these fall into a verbatim loop, whose onset lies a median of 90 tokens after the crossing. None of the remaining 31\%, which end before the crossing, loops. The DPO variant behaves the same way, since 67\% of its responses cross the limit, 75\% of these loop a median of 111 tokens after the crossing, and only 3\% of the others loop. The overflow of the input sequence and the crossing during decoding thus both come from the deployed configuration of an otherwise sound checkpoint.

\subsection{Numeric Overflow in Half Precision}
Molmo2-8B fails in a different way when it runs in half precision. We decode the test videos with all 13 models in float16 at 8, 16, 24, and 32 frames. Apart from Molmo2, no model produces a response made only of exclamation marks or a nonfinite logit in any run. Molmo2 produces such a flood on every one of the 1,000 videos, at each of these frame counts and under the frame sampling of the main experiments. The failure is total from the first step, since every one of its output logits is nonfinite before any token has been generated, and greedy decoding then returns token 0, which is the exclamation mark in its vocabulary, until the token budget is exhausted. In bfloat16, which is the precision of all our main experiments, and in float32, which its official code selects, Molmo2 produces no nonfinite logit and no flood of punctuation on any of the 1,000 videos, although its responses still loop in 24\% and 22\% of the videos, as \cref{tab:precision} in the appendix shows. Float16 represents magnitudes only up to 65,504, whereas bfloat16 keeps the exponent range of float32~\cite{micikevicius2018mixed,kalamkar2019bfloat16}, so an activation that grows large somewhere in a deep decoder can overflow in the former and not in the latter. The flood is therefore a numeric contract fault of Molmo2 in half precision, and a check for nonfinite logits at the first decoding step catches it before any output is generated.

\subsection{Precision of the Main Experiments}\label{sec:precision}
The main experiments run every model in bfloat16, although the official scripts of six models load float16, namely the three LLaVA-NeXT-Video models, LLaVA-OneVision, VideoLLaMA2, and ShareGPT4Video, and that of Molmo2 resolves to float32. We therefore test whether this choice changes the rates that we report. We apply both bfloat16 and float16 under the setting of the main experiments, and we compare bfloat16 with float32 on Molmo2, whose official code selects float32. No response in any of these precisions contains a nonfinite logit, and none is empty, short, or garbled. The two precisions change the outputs token by token, since only 3\%--19\% of the responses of each model are identical, but the rates of degeneration stay close. \Cref{tab:precision} in the appendix shows that no loop rate moves by more than 2\%, that no paired difference in the loop rate or the cap rate is significant under McNemar's exact test ($p\ge0.07$), and that the share of restated sentences moves by at most 0.5\%. The largest moves are on LLaVA-OneVision, which loops in 59\% of its responses in bfloat16 and in 61\% in float16, a paired difference whose 95\% interval runs from -4.6 to +0.3\%, and on Molmo2, which loops in 24\% of its responses in bfloat16 and in 22\% in float32, a paired difference whose 95\% interval runs from -0.1 to +4.2\%, and neither difference is significant. Apart from the float16 overflow of Molmo2, the observed paired differences between bfloat16 and the official precisions are thus at most 2\% in the loop rate, 1\% in the cap rate, and 0.5\% in the share of restated sentences.

\subsection{Sensitivity to Inference Settings}
LLaVA-Video-7B-Qwen2 and LLaVA-Video-7B-Qwen2-Video-Only, the two LLaVA-Video checkpoints built on Qwen2, have a 32,768-position window, so they cannot overflow at 32 frames, but their release still leaves two settings to the inference script. The first is the token layout, namely the spatial pooling and the newline tokens, which the official script overrides with average pooling and no newline token, while the checkpoint configuration specifies bilinear pooling with a newline token after each row. The second is a time instruction that states the video duration and the timestamp of every sampled frame, which the checkpoint configuration enables. We run both checkpoints on the 1,000 videos under every combination of the layout and the time instruction.

\begin{table}[t]
\centering
\caption{Loop rate and mean length under four inference settings.}
\label{tab:settings}
\footnotesize
\compacttable
\setlength{\tabcolsep}{4pt}
\begin{tabular}{lllcc}
\toprule
Model & Layout & Time instruction & Loop & Words \\
\midrule
\multirow{4}{*}{\twoline{LLaVA-Video-7B-}{Qwen2}} & Script & Yes & 2 & 116 \\
 & Script & No & 8 & 361 \\
 & Checkpoint & Yes & 4 & 151 \\
 & Checkpoint & No & 7 & 359 \\
\midrule
\multirow{4}{*}{\twoline{LLaVA-Video-7B-}{Qwen2-Video-Only}} & Script & Yes & 27 & 210 \\
 & Script & No & 16 & 164 \\
 & Checkpoint & Yes & 26 & 226 \\
 & Checkpoint & No & 10 & 168 \\
\bottomrule
\end{tabular}
\end{table}

\Cref{tab:settings} shows that these settings change the amount of repetition substantially but in opposite directions on the two checkpoints. On LLaVA-Video-7B-Qwen2, removing the time instruction raises the loop rate from 2\% to 8\% under the script layout. On LLaVA-Video-7B-Qwen2-Video-Only, removing it more than halves the loop rate under the checkpoint layout, from 26\% to 10\%. The mean length moves in the same direction as the loop rate in all four pairs, since removing the time instruction lengthens the outputs of LLaVA-Video-7B-Qwen2 by 2.4--3.1$\times$ and shortens those of LLaVA-Video-7B-Qwen2-Video-Only by 22\% to 26\%. Neither checkpoint produces a nonfinite logit, and \cref{sec:precision} shows that the loop rate of LLaVA-Video-7B-Qwen2 under the setting of the main experiments is 4\% in both bfloat16 and float16, so a numeric overflow does not explain these differences. The configuration of the inference settings is thus part of the model as deployed. A degeneration rate is a property of a checkpoint together with its contract, and the same weights can loop more than two and a half times as often when a single flag of the script differs.

\section{Attention Behavior of Intrinsic Loops}\label{sec:mechanism}
Once the contract faults of \cref{sec:contract} are removed, loops remain, and they remain unevenly across models. Under a correct configuration, the share of descriptions that contain a verbatim repeat of at least 12 words ranges from 0.4\% for LLaVA-NeXT-Video-7B-DPO to 59\% for LLaVA-OneVision. This section asks what the decoder attends to when it loops. VideoSTF~\cite{cao2026videostf} found that the share of attention on visual tokens decays at the same rate in looping and benign generations, suggesting that the amount of visual attention does not explain a loop. Motivated by this finding, we measure where the attention goes instead of how much of it reaches the visual tokens, across the timeline of the video and the text that the model has written.

\subsection{Attention Probe}
We replay each greedy response under teacher forcing and record the attention of every response token at every decoder layer. For each token and layer, we measure the attention mass on each temporal unit of the video, the attention sink, the prompt text, the earlier response tokens, and the induction targets of the current token. An induction target is the position that immediately follows an earlier occurrence of the token just emitted, which is where a copying circuit~\cite{olsson2022induction} looks in order to reproduce what came next last time. Heads are averaged within a layer, and layers are averaged within a band. A response token is \emph{fresh} if it does not belong to a verbatim copy of an earlier span of at least six tokens, an \emph{onset} token if it opens such a copy, and a \emph{loop} token otherwise, and this span is shorter than the 12 words of the loop rate so that the probe captures the onset of a loop. To relate a copied token to the video, we compare the distribution of its visual attention over temporal units with the same distribution at the token that it copies, using the Jensen-Shannon divergence~\cite{lin1991divergence}, and compare that value with the divergence between fresh tokens that lie the same distance apart. In \Cref{tab:probe}, which averages the middle half of the layers, Video, History, and Induction are the attention mass that a token places on visual tokens, earlier response tokens, and its induction targets, and Centroid is its attention-weighted timeline position, scaled from 0 to 1.

\begin{table}[t]
\centering
\caption{Attention of fresh, onset, and loop tokens.}
\label{tab:probe}
\footnotesize
\compacttable
\setlength{\tabcolsep}{3pt}
\begin{tabular}{llcccc}
\toprule
Model & Token & Video & History & Induction & Centroid \\
\midrule
\multirow{3}{*}{\twoline{LLaVA-Video-7B-}{Qwen2-Video-Only}} & Fresh & 0.150 & 0.462 & 0.012 & 0.43 \\
 & Onset & 0.110 & 0.560 & 0.014 & 0.51 \\
 & Loop & 0.108 & 0.574 & 0.033 & 0.51 \\
\midrule
\multirow{3}{*}{\twoline{LLaVA-}{OneVision-7B}} & Fresh & 0.147 & 0.469 & 0.013 & 0.47 \\
 & Onset & 0.089 & 0.578 & 0.017 & 0.61 \\
 & Loop & 0.073 & 0.582 & 0.037 & 0.64 \\
\midrule
\multirow{3}{*}{Molmo2-8B} & Fresh & 0.265 & 0.454 & 0.013 & 0.44 \\
 & Onset & 0.199 & 0.565 & 0.022 & 0.47 \\
 & Loop & 0.197 & 0.565 & 0.050 & 0.47 \\
\bottomrule
\end{tabular}
\end{table}

\subsection{Temporal Pointer Regression}
\Cref{tab:probe} reports the probe on the 1,000 outputs of each of three models, LLaVA-Video-7B-Qwen2-Video-Only, LLaVA-OneVision-7B, and Molmo2-8B, and the same pattern appears in all three. Loop tokens place less attention on the video than fresh tokens, by 28\%, 50\%, and 26\%, respectively. They move that mass to the response history and place 2.8, 2.8, and 3.8 times as much attention on induction targets. The shift is already present at the onset token, before any repeated text exists. The temporal profile is the more telling result, since the visual attention of a copied token is distributed over the temporal units almost exactly as it was at the token that is being copied, with Jensen-Shannon divergences of 0.020, 0.025, and 0.013 against 0.033, 0.050, and 0.029 for fresh pairs the same distance apart, so a copy roughly halves the divergence that ordinary progress through the description produces. On all three models, the attention-weighted position of loop tokens on the timeline also sits later than that of fresh text. We call this similarity between the frame profiles of copied tokens and their source tokens temporal pointer regression. The probe replays fixed responses under teacher forcing, so it establishes an association between copying and the frame profile and does not show that the regression causes a loop. It also covers only verbatim copies, since it finds the copied tokens by exact matching of token spans.

\subsection{Limits of Attention Analysis}
The attention probe separates copied from fresh tokens well. The ratio of induction mass to visual mass in the last quarter of the layers reaches an area under the ROC curve of 0.92, 0.96, and 0.97 for loop tokens against fresh tokens on the three models. It separates long loops from a short phrase that legitimately names an entity again, such as ``the woman in the black and white patterned swimsuit'', much less well, with areas of 0.65, 0.77, and 0.84, because such a phrase is also produced by copying. Attention alone is therefore a poor trigger for intervention, whereas the length of a verbatim copy is a good one, and the attention pattern is better used to decide where the decoder should look once a loop has been interrupted. This finding motivates the span trigger and the temporal re-grounding of the method in the next section of the paper.

\section{Coverage-Guided Re-Grounding}\label{sec:method}
The analysis of \cref{sec:mechanism} suggests what a repair of intrinsic loops should do. It should stop the decoder from extending a copy of its own text, which a verbatim match detects reliably. It should then shift the decoder's attention toward the frames that the response has covered least, which can lie earlier or later on the timeline, instead of leaving the next words to the language prior. Finally, it should recognize restated sentences, including paraphrases that no verbatim test can see, from the words that they add and the frames that they attend to. CGR does all three at decoding time without training, following the procedure of \cref{alg:pace}, and it changes a decoding step only on a repeated span of the response or after a restated sentence.

\subsection{Notation and Temporal Coverage}
Let $y_{<t}$ be the response generated so far and let the video occupy temporal units $u=1,\dots,F$, where a unit is a frame or, for models that merge frames, a group of frames, and $K_u$ is the set of key positions of its visual tokens. At every decoding step, we record the attention that the current query places on the visual tokens in a set $\mathcal{M}$ of monitored layers, which is the middle half of the decoder, and normalize it over the temporal units into the frame profile
\begin{equation}
\label{eq:profile}
\pi_t(u)=\frac{\sum_{\ell\in\mathcal{M}}\sum_{h}\sum_{k\in K_u}a^{(\ell,h)}_{t,k}}{\sum_{u'}\sum_{\ell\in\mathcal{M}}\sum_{h}\sum_{k\in K_{u'}}a^{(\ell,h)}_{t,k}},
\end{equation}
where $a^{(\ell,h)}_{t,k}$ is the attention weight that head $h$ of layer $\ell$ places on key $k$ at step $t$, obtained by a softmax over the attention logits $e^{(\ell,h)}_{t,k}$. Let $c_t(u)$ denote the coverage of unit $u$ before step $t$, defined as the average share of attention that the unit received at the earlier single-token decoding steps $\mathcal{S}_t$ of the response, $c_t(u)=\frac{1}{|\mathcal{S}_t|}\sum_{s\in\mathcal{S}_t}\pi_s(u)$, and let $d_t(u)$ denote its coverage deficit, defined as $d_t(u)=\operatorname{clip}\bigl(F\,(1/F-c_t(u)),-1,1\bigr)$, which is positive for units that have received less than a uniform share. Coverage starts with no profile, and a profile that is recorded inside a re-grounding window reflects the biased attention. When CGR discards a sentence, it drops the profiles of the removed tokens, so $\mathcal{S}_t$ holds only the steps of the retained prefix, and the coverage is recomputed from their stored profiles. Monitoring only accesses the attention pattern, and the model's attention kernel computes every layer's output.

\subsection{Span Trigger}
Let $z_t(v)$ be the output logit of token $v$ at step $t$, and let $L_t(v)$ be the length of the longest suffix of $y_{<t}$ that, extended by token $v$, repeats an earlier span of the response. CGR follows the span penalty of DRY~\cite{weidmann2026dry} and lowers the logit of every token that would extend a repeat of at least $A$ tokens,
\begin{equation}
z'_t(v)=z_t(v)-\mu\,b^{\,L_t(v)-A}\,\mathbb{I}\bigl[L_t(v)\ge A\bigr],
\end{equation}
so that an isolated reuse of a word is never penalized and the penalty grows geometrically with the length of the copy. The penalty applies at every step, but only to candidates that would extend such a repeat. When the longest active copy reaches $L_{\text{trig}}$ tokens and no window is open, the trigger opens a re-grounding window for the next $W$ steps and records the span $S$ that runs from the start of the copied source to the start of the copy. We denote the set of key positions of this span by $K_S$.

\begin{algorithm}[t]
\caption{CGR decoding.}
\label{alg:pace}
\begin{algorithmic}[1]
\REQUIRE input with visual units $u=1,\dots,F$, token budget, monitored layers $\mathcal{M}$, span penalty $\mu$, $b$, and $A$, trigger length $L_{\text{trig}}$, window lengths $W$ and $W_s$, bias $\beta$, damping $\gamma$, thresholds $\nu_0$ and $\delta_0$, and repair budget $R$
\STATE $y\gets()$, $r\gets0$, $s_{\text{last}}\gets\varnothing$, no window, no banned token
\WHILE{$y$ has not ended and $|y|<$ budget}
\STATE compute logits $z$ with the attention bias of the active window, and record $\pi_t$
\STATE penalize each candidate that extends a repeat of at least $A$ tokens, and mask the banned tokens
\STATE $y_t\gets\arg\max z$ and append it to $y$
\IF{the longest active copy reaches $L_{\text{trig}}$ and no window is active}
\STATE compute $d_{t_0}$, and open a window of $W$ steps with bias $\beta d_{t_0}$ and damping $\gamma$ on $K_S$
\ENDIF
\IF{$y_t$ ends a sentence $\sigma$ of at least four words that starts at boundary $s$, with $\nu(\sigma)\le\nu_0$ and $\delta(\sigma)\le\delta_0$}
\IF{$s=s_{\text{last}}$ or $r=R$ or the budget is spent}
\STATE remove $\sigma$, end the response at $s$, and stop
\ELSE
\STATE remove $\sigma$ and its profiles, ban its first token at $s$, and open a window of $W_s$ steps with bias $\beta d_s$ and damping $\gamma$ on the matched sentence
\STATE $s_{\text{last}}\gets s$, $r\gets r+1$
\ENDIF
\ENDIF
\ENDWHILE
\RETURN $y$
\end{algorithmic}
\end{algorithm}

\subsection{Temporal Re-Grounding}
Inside a window that opens at step $t_0$, CGR adds a bias to the attention logits of the current query in the monitored layers before the softmax,
\begin{equation}
\label{eq:bias}
\tilde{e}^{(\ell,h)}_{t,k}=e^{(\ell,h)}_{t,k}+\beta\,d_{t_0}(u_k)\,\mathbb{I}[k\in K]-\gamma\,\mathbb{I}[k\in K_S],
\end{equation}
where $u_k$ is the unit that owns visual key $k$, and $K=\bigcup_u K_u$ is the set of all visual keys. The deficit $d_{t_0}$ is computed once, when the window opens, from the profiles of the tokens that the response holds at that step, so it never depends on the query that it biases and stays fixed for the whole window. The first term shifts attention toward the units that the response has covered least, which can lie earlier or later on the timeline, and away from the units that it has covered most, so it counters the return of a copied token to the frames of its source. The second term weakens the copying route that was sustaining the loop. The bias acts only on single-token decoding steps, so the cached keys and values are never modified.

\subsection{Sentence-Level Restatement Control}
A restated sentence need not copy any span, so CGR also checks every sentence as it is completed, independently of the span trigger. Let $\nu(\sigma)$ denote the new-word ratio of a sentence $\sigma$, which is the proportion of its content words that do not occur earlier in the response, where content words are words of more than three letters outside a fixed stop list. Let $\delta(\sigma)$ denote its temporal overlap, defined as the smallest Jensen-Shannon divergence $\mathrm{JS}$ between its frame profile and that of any earlier sentence $\sigma'$, $\delta(\sigma)=\min_{\sigma'}\mathrm{JS}\bigl(\bar\pi_\sigma,\bar\pi_{\sigma'}\bigr)$, where $\bar\pi_\sigma$ sums $\pi_t$ over the tokens of $\sigma$ and renormalizes. A sentence of at least four words with $\nu(\sigma)\le\nu_0$ and $\delta(\sigma)\le\delta_0$ is a restatement since it adds almost no new words and was produced while attending to the same frames as an earlier sentence. CGR then discards the sentence and its profiles, bans its first token at that position, and regenerates from the sentence boundary with a re-grounding window of $W_s$ steps. This window follows \cref{eq:bias}, with the deficit computed at the boundary from the retained prefix and the damping applied to the key positions of the earlier sentence that the restatement matched. If the sentence regenerated at the same boundary is again a restatement, if $R$ restatements have already been repaired in the response, or if the token budget is exhausted, CGR stops early, removing the restated sentence and ending the response at that boundary.

\begin{table}[t]
\centering
\caption{Frame sampling of the evaluated models.}
\label{tab:models}
\footnotesize
\compacttable
\setlength{\tabcolsep}{4pt}
\begin{tabular}{>{\raggedright\arraybackslash}p{4.4cm}>{\raggedright\arraybackslash}p{3.8cm}}
\toprule
Model & Frame sampling \\
\midrule
LLaVA-Video-7B-Qwen2 & 32, uniform, with timestamps \\
LLaVA-Video-7B-Qwen2-Video-Only & 32, uniform, with timestamps \\
LLaVA-NeXT-Video-7B & 1 per second or 32 uniform \\
LLaVA-NeXT-Video-7B-DPO & 1 per second or 32 uniform \\
LLaVA-NeXT-Video-32B-Qwen & 1 per second or 32 uniform \\
LLaVA-OneVision-7B & 32, uniform \\
VideoLLaMA2-7B & 8, segment midpoints \\
ShareGPT4Video-8B & 16, tiled into one image \\
Qwen2.5-VL-7B & 2 per second or 32 uniform \\
Qwen3-VL-8B & 2 per second or 32 uniform \\
InternVL3.5-8B & 32, segment midpoints \\
MiniCPM-V-2.6 & 1 per second or 32 uniform \\
Molmo2-8B & 2 per second or 32 uniform \\
\bottomrule
\end{tabular}
\end{table}

\subsection{Properties and Cost}
CGR leaves greedy decoding unchanged until a copy of $A$ tokens forms or a restatement is detected. Thus, when neither event occurs, the response is identical to that of greedy decoding, and Appendix~\ref{app:intervene} reports how often each step of CGR acts. Its added work per step is one query-key product per monitored layer and the suffix matching of the span trigger, together with a comparison of word sets and frame profiles at each sentence boundary. Each repaired sentence re-runs the forward pass over the input sequence once. All operations act on attention logits and output logits through an attention wrapper, so CGR applies to any decoder that exposes its visual token positions. We use it unchanged, with the same hyperparameters, on every model in the next section.

\begin{table*}[t]
\centering
\caption{Comparison of decoding methods.}
\label{tab:main}
\footnotesize
\compacttable
\renewcommand{\arraystretch}{0.892}
\begin{tabular}{llccccccc}
\toprule
Model (language model) & Method & Loop & Cap & Restated & Distinct & Words & QA & Unsupported \\
\midrule
\multirow{4}{*}{\begin{tabular}[c]{@{}l@{}}LLaVA-Video-7B-Qwen2\\(Qwen2-7B)\end{tabular}} & Greedy & 4 & 0 & 4.0 & 84 & 151 & 66.4 & 22.4 \\
 & Repetition penalty & 0.2 & 0 & 0.4 & 101 & 151 & 66.1 & 26.2 \\
 & DRY & 0 & 0 & 1.1 & 85 & 148 & 65.9 & 23.4 \\
 & CGR & 0 & 0 & 0.8 & 89 & 160 & 66.4 & 21.5 \\
\midrule
\multirow{4}{*}{\begin{tabular}[c]{@{}l@{}}LLaVA-Video-7B-\\Qwen2-Video-Only\\(Qwen2-7B)\end{tabular}} & Greedy & 26 & 3 & 23.0 & 93 & 226 & 66.3 & 28.6 \\
 & Repetition penalty & 5 & 0 & 3.2 & 117 & 210 & 65.2 & 33.0 \\
 & DRY & 0.4 & 0 & 4.7 & 97 & 204 & 66.6 & 29.0 \\
 & CGR & 0 & 0 & 2.7 & 100 & 209 & 66.3 & 28.1 \\
\midrule
\multirow{4}{*}{\begin{tabular}[c]{@{}l@{}}LLaVA-NeXT-Video-7B\\(Vicuna-7B)\end{tabular}} & Greedy & 6 & 4 & 16.0 & 85 & 200 & 60.4 & 51.8 \\
 & Repetition penalty & 0 & 0 & 0.1 & 103 & 159 & 60.2 & 49.4 \\
 & DRY & 0 & 0 & 0.8 & 87 & 172 & 60.9 & 49.8 \\
 & CGR & 0 & 0 & 0.5 & 94 & 203 & 61.4 & 49.6 \\
\midrule
\multirow{4}{*}{\begin{tabular}[c]{@{}l@{}}LLaVA-NeXT-Video-7B-DPO\\(Vicuna-7B)\end{tabular}} & Greedy & 0.4 & 0 & 0.4 & 98 & 181 & 61.3 & 41.2 \\
 & Repetition penalty & 0 & 0 & 0 & 119 & 181 & 62.0 & 41.0 \\
 & DRY & 0 & 0 & 0.3 & 96 & 175 & 61.1 & 40.6 \\
 & CGR & 0 & 0 & 0.2 & 107 & 209 & 62.1 & 41.5 \\
\midrule
\multirow{4}{*}{\begin{tabular}[c]{@{}l@{}}LLaVA-NeXT-Video-32B-Qwen\\(Qwen1.5-32B)\end{tabular}} & Greedy & 3 & 0.2 & 3.9 & 85 & 149 & 67.0 & 28.5 \\
 & Repetition penalty & 0 & 0 & 0.5 & 100 & 155 & 65.5 & 29.1 \\
 & DRY & 0 & 0 & 0.9 & 86 & 148 & 66.2 & 27.7 \\
 & CGR & 0 & 0 & 0.4 & 89 & 157 & 66.3 & 26.8 \\
\midrule
\multirow{4}{*}{\begin{tabular}[c]{@{}l@{}}LLaVA-OneVision-7B\\(Qwen2-7B)\end{tabular}} & Greedy & 59 & 10 & 44.9 & 81 & 296 & 64.9 & 30.0 \\
 & Repetition penalty & 9 & 0 & 4.6 & 117 & 219 & 65.5 & 33.5 \\
 & DRY & 1 & 0 & 8.5 & 89 & 220 & 65.1 & 30.0 \\
 & CGR & 0.2 & 0 & 4.3 & 91 & 215 & 65.6 & 29.7 \\
\midrule
\multirow{4}{*}{\begin{tabular}[c]{@{}l@{}}VideoLLaMA2-7B\\(Mistral-7B)\end{tabular}} & Greedy & 1 & 0.6 & 6.4 & 57 & 107 & 61.0 & 45.2 \\
 & Repetition penalty & 0.2 & 0 & 0.3 & 56 & 85 & 61.8 & 43.2 \\
 & DRY & 0 & 0 & 0.4 & 56 & 100 & 61.1 & 45.5 \\
 & CGR & 0 & 0 & 0.8 & 58 & 106 & 62.1 & 47.2 \\
\midrule
\multirow{4}{*}{\begin{tabular}[c]{@{}l@{}}ShareGPT4Video-8B\\(Llama-3-8B)\end{tabular}} & Greedy & 42 & 7 & 27.6 & 122 & 361 & 61.7 & 45.0 \\
 & Repetition penalty & 0.4 & 0 & 0.4 & 177 & 306 & 62.1 & 46.9 \\
 & DRY & 0 & 0 & 3.2 & 134 & 321 & 62.1 & 43.2 \\
 & CGR & 0 & 0 & 2.1 & 144 & 351 & 61.8 & 40.6 \\
\midrule
\multirow{4}{*}{\begin{tabular}[c]{@{}l@{}}Qwen2.5-VL-7B\\(Qwen2.5-7B)\end{tabular}} & Greedy & 1 & 0 & 0.6 & 97 & 173 & 63.9 & 17.1 \\
 & Repetition penalty & 0 & 0 & 0.2 & 129 & 191 & 63.9 & 19.6 \\
 & DRY & 0 & 0 & 0.2 & 97 & 173 & 63.4 & 17.5 \\
 & CGR & 0 & 0 & 0.5 & 103 & 193 & 63.7 & 17.0 \\
\midrule
\multirow{4}{*}{\begin{tabular}[c]{@{}l@{}}Qwen3-VL-8B\\(Qwen3-8B)\end{tabular}} & Greedy & 0.6 & 0.4 & 0.9 & 134 & 242 & 67.4 & 26.0 \\
 & Repetition penalty & 0 & 0 & 0 & 174 & 259 & 68.1 & 28.4 \\
 & DRY & 0 & 0 & 0.2 & 135 & 241 & 67.0 & 25.5 \\
 & CGR & 0 & 0 & 0.2 & 146 & 285 & 68.1 & 25.6 \\
\midrule
\multirow{4}{*}{\begin{tabular}[c]{@{}l@{}}InternVL3.5-8B\\(Qwen3-8B)\end{tabular}} & Greedy & 1 & 0.8 & 11.0 & 57 & 99 & 63.5 & 30.6 \\
 & Repetition penalty & 0 & 0 & 0.1 & 65 & 89 & 64.5 & 28.1 \\
 & DRY & 0 & 0 & 0.9 & 56 & 92 & 64.1 & 29.9 \\
 & CGR & 0 & 0 & 0.8 & 58 & 96 & 63.7 & 29.3 \\
\midrule
\multirow{4}{*}{\begin{tabular}[c]{@{}l@{}}MiniCPM-V-2.6\\(Qwen2-7B)\end{tabular}} & Greedy & 2 & 0 & 1.2 & 109 & 211 & 63.4 & 23.3 \\
 & Repetition penalty & 0 & 0 & 0 & 163 & 213 & 62.2 & 25.7 \\
 & DRY & 0 & 0 & 0.6 & 109 & 207 & 63.9 & 23.4 \\
 & CGR & 0 & 0 & 0.4 & 121 & 246 & 64.7 & 22.0 \\
\midrule
\multirow{4}{*}{\begin{tabular}[c]{@{}l@{}}Molmo2-8B\\(Qwen3-8B)\end{tabular}} & Greedy & 24 & 6 & 16.6 & 132 & 372 & 67.9 & 53.8 \\
 & Repetition penalty & 21 & 5 & 14.0 & 136 & 371 & 68.3 & 52.7 \\
 & DRY & 0 & 0 & 2.6 & 138 & 333 & 68.4 & 52.3 \\
 & CGR & 0 & 0 & 2.1 & 149 & 380 & 67.9 & 52.6 \\
\bottomrule
\end{tabular}
\end{table*}

\section{Experiments}\label{sec:experiments}

\subsection{Experimental Setup}\label{sec:setup}
\begin{table*}[t]
\centering
\caption{Ablation of CGR components.}
\label{tab:ablation}
\footnotesize
\compacttable
\begin{tabular}{lcccccccc}
\toprule
\multicolumn{1}{c}{\multirow{2}{*}{Variant}} & \multicolumn{4}{c}{LLaVA-OneVision-7B} & \multicolumn{4}{c}{ShareGPT4Video-8B} \\
\cmidrule(lr){2-5}\cmidrule(lr){6-9}
 & Loop & Restated & Distinct & Unsupported & Loop & Restated & Distinct & Unsupported \\
\midrule
Greedy & 59 & 44.9 & 81 & 30.0 & 42 & 27.6 & 122 & 45.0 \\
Span penalty only & 1 & 8.5 & 89 & 30.0 & 0 & 3.2 & 134 & 43.2 \\
Without restatement control & 1 & 12.8 & 101 & 30.0 & 0 & 3.2 & 149 & 40.7 \\
Without early stop & 0.5 & 8.8 & 99 & 29.3 & 0 & 2.8 & 144 & 41.0 \\
Without re-grounding & 0.5 & 3.2 & 86 & 30.7 & 0 & 1.8 & 135 & 43.6 \\
CGR & 0.2 & 4.3 & 91 & 29.7 & 0 & 2.1 & 144 & 40.6 \\
\bottomrule
\end{tabular}
\end{table*}

\noindent\textbf{Models and Data.} We evaluate 13 mainstream VideoLLMs, namely LLaVA-Video-7B-Qwen2~\cite{zhang2025llavavideo}, LLaVA-Video-7B-Qwen2-Video-Only~\cite{zhang2025llavavideo}, LLaVA-NeXT-Video-7B~\cite{zhang2024llavanextvideo}, LLaVA-NeXT-Video-7B-DPO~\cite{zhang2024llavanextvideo}, LLaVA-NeXT-Video-32B-Qwen~\cite{zhang2024llavanextvideo}, LLaVA-OneVision-7B~\cite{li2025llavaonevision}, VideoLLaMA2-7B~\cite{cheng2024videollama2}, ShareGPT4Video-8B~\cite{chen2024sharegpt4video}, Qwen2.5-VL-7B~\cite{bai2025qwen25vl}, Qwen3-VL-8B~\cite{bai2025qwen3vl}, InternVL3.5-8B~\cite{wang2025internvl35}, MiniCPM-V-2.6~\cite{yao2024minicpmv}, and Molmo2-8B~\cite{clark2026molmo2}. Every model runs under a corrected contract, namely its own chat template and frame sampling, bfloat16 weights, and, for the two Vicuna-based models, the positional interpolation that their release intends, as \cref{sec:contract} describes. We use bfloat16 because it avoids the float16 overflow of Molmo2, and \cref{sec:precision} shows that it gives loop and cap rates within 2\% of those in float16 and float32 on every model that we compare in two precisions. We test on 1,000 videos that we sample at random from the testbed of VideoSTF~\cite{cao2026videostf}, which draws on widely used video datasets such as LLaVA-Video-178K~\cite{zhang2025llavavideo}, NExT-QA~\cite{xiao2021nextqa}, ActivityNet-QA~\cite{yu2019activitynetqa}, and LLaVA-Hound~\cite{zhang2024llava-hound}. Every description is generated with the instruction ``Please describe this video in detail.'', greedy decoding, and a budget of 1,024 new tokens. \Cref{tab:models} lists the frame sampling of each model as released. A model that samples at a fixed rate takes 32 uniform frames when its rate gives more.

\noindent\textbf{Repetition Metrics.} We report three granularities of repetition because a method can suppress one while leaving another untouched. The loop rate is the share of outputs that contain a verbatim repeat of at least 12 words, and the cap rate is the share of outputs that exhaust the token budget. The restatement rate is the share of sentences whose LaBSE~\cite{feng2022labse} embedding has a cosine similarity of at least 0.8 with an earlier sentence of the same output, which counts exact repeats of earlier sentences together with paraphrases that no verbatim measure sees. Mean length in words and the number of distinct words per output show whether a method removes repetition by cutting content.

\noindent\textbf{Grounding Metrics.} Removing repetition is worthless if the text that replaces it is less faithful to the video, so we measure grounding in two independent ways. Caption-grounded question answering (QA) gives a text-only judge, Qwen2.5-7B-Instruct~\cite{yang2024qwen25}, the description alone and asks it the NExT-QA multiple-choice questions of the video, which covers 400 videos and 3,262 questions and rewards descriptions that carry verifiable content. The sentence-level judge, Qwen2.5-VL-7B~\cite{bai2025qwen25vl}, watches the video and returns the probability that each distinct sentence of a description is correct. We count a sentence as unsupported when that probability is below 0.5 and report the share of unsupported sentences. Repeats are scored once, so loops cannot lower this share. Appendix~\ref{app:impl} gives the prompts of both judges and how words and sentences are split.

\noindent\textbf{Baselines and Hyperparameters.} We compare CGR with greedy decoding, the multiplicative repetition penalty~\cite{keskar2019ctrl} at 1.1, which VideoSTF found to be the least harmful setting, and DRY~\cite{weidmann2026dry} with its default parameters. CGR uses $\mu=0.8$, $b=1.75$, and $A=2$, the default span penalty of DRY, together with $L_{\text{trig}}=3$, $W=32$, $\beta=\gamma=4$, $\nu_0=0.2$, $\delta_0=0.02$, $W_s=48$, and $R=3$, and the monitored layers $\mathcal{M}$ are the middle half of the decoder. The two restatement thresholds are calibrated on the attention probes of \cref{sec:mechanism}. The remaining values are set on LLaVA-Video-7B-Qwen2-Video-Only, and all of them are used unchanged for every model. The probes and the outputs on which the remaining values are set both come from the 1,000 test videos, so no separate calibration split exists, and \cref{sec:sens} tests how much the results depend on these values.

\subsection{Main Results}
\Cref{tab:main} compares the four decoding methods on all 13 models and the 1,000 videos, and the averages that we discuss are taken over the 13 models unless stated otherwise. Under greedy decoding, 13\% of descriptions contain a verbatim loop on average, and the rate reaches 59\% on LLaVA-OneVision, 42\% on ShareGPT4Video, 26\% on the Video-Only variant of LLaVA-Video, and 24\% on Molmo2. CGR lowers the loop rate to 0.02\% on average, leaving loops only in 0.2\% of the outputs of LLaVA-OneVision, removes every output that exhausts the token budget, and lowers the share of restated sentences from 12.0\% to 1.2\%, the lowest value among the four decoding methods. DRY comes close on verbatim loops, with 0.1\% on average and loops left only on the Video-Only variant (0.4\%) and LLaVA-OneVision (1\%), but it restates more sentences (1.9\%), and CGR restates less than DRY on 10 models. The repetition penalty still leaves 3\% of the outputs looping and 1.8\% of the sentences restated, mostly on Molmo2.

The methods differ most in what they leave behind. DRY removes repetition partly by shortening the descriptions, from 213 to 195 words on average, whereas CGR keeps their length at 216 words and produces more distinct words than DRY on every model. The repetition penalty reaches the highest count of distinct words, but it does so by forcing the decoder away from every word that it has already used, so that synonyms replace the names of people and objects instead of new content being added, and the two grounding measures make that difference visible.

The caption-grounded QA accuracy of CGR is 64.6\% on average against 64.2\% for greedy decoding, and it lies below greedy decoding on two models, by 0.2\% on Qwen2.5-VL and by 0.7\% on LLaVA-NeXT-Video-32B. Across all 13 models, CGR also has the lowest average share of unsupported sentences, 33.2\% against 34.1\% for greedy decoding, 33.7\% for DRY, and 35.1\% for the repetition penalty, which raises the share on eight of the 13 models. CGR matches or lowers the share of greedy decoding on 11 models and raises it on two, by 0.3\% on LLaVA-NeXT-Video-7B-DPO and by 2.0\% on VideoLLaMA2. On the four models where repetition is most severe, namely LLaVA-OneVision, ShareGPT4Video, the Video-Only variant of LLaVA-Video, and Molmo2, CGR lowers the share of unsupported sentences.

\subsection{Ablation Study}
\Cref{tab:ablation} removes one component of CGR at a time on the 1,000 videos of the two models with the most repetition, LLaVA-OneVision-7B and ShareGPT4Video-8B. The span penalty alone is equivalent to DRY, removing restatement control leaves the trigger and re-grounding, removing the early stop keeps restated sentences whose repair failed, and removing re-grounding keeps the span penalty and restatement control but turns off both the coverage bias and the damping of the copied source.

Each component accounts for a distinct part of the result. The span penalty removes almost all verbatim loops by itself, but on LLaVA-OneVision it leaves 8.5\% of sentences restating earlier ones and shortens the descriptions, so it trades repetition for content. Re-grounding is what recovers that content, raising the number of distinct words from 89 to 101 on LLaVA-OneVision and from 134 to 149 on ShareGPT4Video, and on ShareGPT4Video it also lowers the share of unsupported sentences from 43.2\% to 40.7\%. Without restatement control, however, part of the recovered length is restatement, which reaches 12.8\% of sentences on LLaVA-OneVision. Restatement control removes most of it, and the early stop does the larger share of that work, since keeping restated sentences after a failed repair leaves restatement at 8.8\%. Removing re-grounding gives the lowest restatement of all, 3.2\% and 1.8\%, but on both models it also gives fewer distinct words than any other variant with restatement control and the highest share of unsupported sentences of all repaired variants. Relative to this variant, CGR keeps more distinct words (91 against 86 and 144 against 135) and fewer unsupported sentences (29.7\% against 30.7\% and 40.6\% against 43.6\%), while restating more (4.3\% against 3.2\% and 2.1\% against 1.8\%).

\subsection{Hyperparameter Sensitivity}\label{sec:sens}
\Cref{tab:sens} varies one hyperparameter of CGR at a time on LLaVA-Video-7B-Qwen2-Video-Only, the model on which they are set. At the default values, CGR restates 2.7\% of the sentences of this model and uses 100 distinct words, against 23.0\% and 93 for greedy decoding in \cref{tab:main}. No setting lets verbatim loops return since the loop rate stays at or below 0.5\% throughout, versus 26\% for greedy decoding. The restatement thresholds trade restatement against length in the expected direction, with stricter values ($\nu_0=0.3$ or $\delta_0=0.05$) repairing more sentences and cutting restatement to about 2\% at the cost of a few distinct words, and looser values keeping more words and allowing up to 3.6\% restatement. The window length, the repair budget, and the trigger length change little, and stronger steering or damping lengthens the descriptions slightly. Every setting restates less than DRY (4.7\%), and every setting keeps at least as many distinct words, so the gains of CGR do not depend on a narrow choice of values.

\subsection{Decoding Cost}
\begin{table}[t]
\centering
\caption{Hyperparameter sensitivity of CGR.}
\label{tab:sens}
\footnotesize
\compacttable
\setlength{\tabcolsep}{3pt}
\begin{tabular}{lcccccc}
\toprule
\multicolumn{1}{c}{\multirow{2}{*}{Default}} & \multicolumn{3}{c}{Lower value} & \multicolumn{3}{c}{Higher value} \\
\cmidrule(lr){2-4}\cmidrule(lr){5-7}
 & Value & Restated & Distinct & Value & Restated & Distinct \\
\midrule
$\nu_0=0.2$ & 0.1 & 3.4 & 105 & 0.3 & 2.1 & 99 \\
$\delta_0=0.02$ & 0.01 & 3.6 & 105 & 0.05 & 2.3 & 99 \\
$W=32$ & 16 & 2.8 & 101 & 64 & 2.6 & 102 \\
$\beta=4$ & 2 & 2.9 & 101 & 8 & 3.5 & 103 \\
$\gamma=4$ & 2 & 2.6 & 99 & 8 & 3.5 & 104 \\
$L_{\text{trig}}=3$ & -- & -- & -- & 5 & 3.1 & 99 \\
$R=3$ & 1 & 2.6 & 101 & 6 & 2.6 & 101 \\
\bottomrule
\end{tabular}
\end{table}

We measure the decoding cost of CGR on a subset of 100 videos for LLaVA-OneVision and Qwen2.5-VL, each method alone on a single GPU. On Qwen2.5-VL, which rarely loops, CGR takes 7.9 seconds per video against 7.0 seconds for greedy decoding and 7.1 seconds for DRY, a factor of 1.12 that comes from extracting the attention pattern of the monitored layers and from the occasional sentence repair. On LLaVA-OneVision, CGR needs 40.3 milliseconds per generated token against 28.9 milliseconds for greedy decoding because every repaired sentence repeats the forward pass over the input sequence, and its time per video is 1.16 times that of greedy decoding, 10.2 against 8.8 seconds. On this model, CGR stops the loops that run greedy decoding to the token budget, and the shorter generations that result offset part of the overhead that CGR adds to each token.

\FloatBarrier
\section{Discussion and Limitations}\label{sec:discussion}

\noindent\textbf{Configuration as Part of the Model.} The contract faults of \cref{sec:contract} come from ordinary deployment choices and change the failure rate of a model by an order of magnitude, so a degeneration rate, or any other quality measure of a VideoLLM, should be reported together with the configuration that produced it. Before serving, a deployer can cheaply check the position budget against the input sequence and the longest allowed response, and test for nonfinite logits at the first decoding step.

\noindent\textbf{Grounding Measures.} Both grounding measures rely on automatic judges, which lets the evaluation cover all 13 models and every decoding method, and we compare the methods within each model. A judge that processes more frames at full resolution would also support comparisons across models, and we leave such a judge, together with further sentence encoders for measuring the restatement rate, to future work.

\noindent\textbf{Evaluation Scope.} All results use one instruction, greedy decoding, and videos of moderate length. Sampling-based decoding, question answering with long answers, and much longer videos remain to be tested. In a long video, each temporal unit stands for more of the content, so the temporal coverage term of CGR may need a hierarchical form that tracks coverage within each unit as well as across the units that make up the whole video.

\section{Conclusion}\label{sec:conclusion}
Output degeneration in VideoLLMs has two separate origins that call for different remedies. Empty, short, garbled, and looping responses come from contract faults, such as a position overflow that a released inference script leaves in place or a numeric overflow in half precision, and these responses disappear once the configuration matches what the checkpoint was trained for. The loops that remain are associated with temporal pointer regression, where a copied token attends to the same frames as the token that it copies. CGR builds on this observation with a training-free repair that penalizes the extension of repeated spans, shifts attention toward under-covered frames, and ends a response whose sentences keep restating earlier ones. On 13 mainstream VideoLLMs and 1,000 videos, it nearly removes verbatim loops and lowers the share of restated sentences from 12.0\% to 1.2\%, with mean grounding scores close to those of greedy decoding. These findings show that the reliability of a VideoLLM depends on its deployed configuration as well as on its weights, so a degeneration rate is meaningful only together with the configuration that produced it, and that loops are better repaired by restoring grounding than by penalizing words. Auditing the configuration before serving and re-grounding the decoder during generation can together make VideoLLMs more dependable when deployed and their evaluation more reproducible across studies.

\section*{Acknowledgments}
The authors thank the anonymous reviewers for their constructive comments, which helped to improve this paper.

\bibliographystyle{IEEEtran}
\bibliography{refs}

\twocolumn[{\centering{\LARGE\bfseries Diagnosing and Repairing Output Degeneration\\in Video Large Language Models\par}\vspace{6pt}{\Large Appendix\par}\vspace{16pt}}]
\appendices

\section{Implementation Details}\label{app:impl}
\noindent\textbf{Hardware and Software.} All experiments run on a server with two NVIDIA RTX 6000 Ada GPUs with 48 GB of memory each. Every model runs with the Hugging Face Transformers library in the version that its released code requires, between 4.40 and 4.57, and LLaVA-NeXT-Video-32B-Qwen is split across both GPUs while every other model runs on one. Decoding is greedy, with a budget of 1,024 new tokens, and every batch holds a single video.

\noindent\textbf{Words and Sentences.} Words are lowercase alphanumeric strings, sentences end at final punctuation or a line break, and only sentences of at least four words are scored.

\noindent\textbf{Judges.} \Cref{tab:prompts} gives the prompts of both judges. The caption-grounded QA judge answers each NExT-QA question with the option letter that has the highest logit. The sentence judge receives video frames at a reduced resolution, it scores each distinct sentence of a description once, and its probability of correctness is the softmax of the summed probabilities of the tokens for ``Yes'' against those for ``No''.

\begin{table}[!h]
\centering
\caption{Prompts of the two judges.}
\label{tab:prompts}
\footnotesize
\compacttable
\begin{tabular}{@{}>{\raggedright\arraybackslash}p{0.97\columnwidth}@{}}
\toprule
\textbf{Caption-grounded QA judge}, system message \\
\texttt{You answer questions about a video using only the given description of the video.} \\
\textbf{Caption-grounded QA judge}, user message \\
\texttt{Video description:} \textit{description} \texttt{Question:} \textit{question}\texttt{?} \texttt{A.}\,\textit{option} \ldots{} \texttt{E.}\,\textit{option} \texttt{Answer with the letter of the best option only.} \\
\midrule
\textbf{Sentence judge}, user message after the frames \\
\texttt{Here is one sentence taken from a description of this video:} \texttt{"}\textit{sentence}\texttt{"} \texttt{Is everything stated in this sentence correct according to the video? Answer Yes or No.} \\
\bottomrule
\end{tabular}
\end{table}

\section{Frequency of CGR Interventions}\label{app:intervene}
\Cref{tab:intervene} counts the interventions of CGR in the main experiment. Identical is the share of outputs that equal those of greedy decoding, Window the share where a re-grounding window opens, Repair the share where restatement control acts at least once, and Stopped the share that the early stop ends. The span trigger opens a re-grounding window as soon as the response copies three tokens of its own text, and such short copies occur in almost every description. A window therefore opens in 71\% to 99\% of the outputs, and only 0\% to 28\% of the outputs of CGR are identical to those of greedy decoding. These windows last only 32 steps, which is why CGR matches greedy decoding step by step but not response by response. The sentence-level restatement control acts far more selectively. It acts on a restated sentence in 2\% to 14\% of the outputs of the nine models that rarely loop, and in 31\% to 65\% of the outputs of the four models with the most repetition, where it closes 8\% to 34\% of all descriptions early. The ablation in \cref{tab:ablation} in the main text shows that this early stop removes most of the restatement that the span trigger and the re-grounding window leave behind on their own.

\begin{table}[!t]
\centering
\caption{Frequency of CGR interventions.}
\label{tab:intervene}
\footnotesize
\compacttable
\setlength{\tabcolsep}{2.6pt}
\begin{tabular}{lcccc}
\toprule
Model & Identical & Window & Repair & Stopped \\
\midrule
LLaVA-Video-7B-Qwen2 & 21 & 75 & 7 & 2 \\
\twoline{LLaVA-Video-7B-}{Qwen2-Video-Only} & 6 & 93 & 31 & 17 \\
LLaVA-NeXT-Video-7B & 0 & 99 & 14 & 0.6 \\
LLaVA-NeXT-Video-7B-DPO & 1 & 96 & 2 & 0.2 \\
LLaVA-NeXT-Video-32B-Qwen & 17 & 79 & 5 & 1 \\
LLaVA-OneVision-7B & 1 & 98 & 65 & 34 \\
VideoLLaMA2-7B & 14 & 83 & 5 & 0 \\
ShareGPT4Video-8B & 0.8 & 99 & 49 & 8 \\
Qwen2.5-VL-7B & 7 & 89 & 8 & 0.8 \\
Qwen3-VL-8B & 6 & 92 & 11 & 1 \\
InternVL3.5-8B & 28 & 71 & 3 & 0 \\
MiniCPM-V-2.6 & 9 & 89 & 8 & 0.2 \\
Molmo2-8B & 0.2 & 99 & 62 & 26 \\
\bottomrule
\end{tabular}
\end{table}

\section{Input Length and Context Window}\label{app:context}
\Cref{tab:context} compares the length of the input sequences in the main experiment with the context window of each language model. LLaVA-NeXT-Video-7B and LLaVA-NeXT-Video-7B-DPO, the two Vicuna-based models, are the only ones whose input sequences exceed the positions seen in training, by up to 561 positions before any token is generated, and all our main results run them with the restored interpolation of \cref{sec:contract} in the main text. ShareGPT4Video comes closest among the others, since its longest input sequence and the full budget of 1,024 new tokens fill about half of its 8,192 positions, and every other model stays far below its window. Position overflow is thus specific to the Vicuna-based checkpoints, and the other models loop inside their trained range of positions.

\begin{table}[!t]
\centering
\caption{Mean and longest input length and context window (tokens).}
\label{tab:context}
\footnotesize
\compacttable
\setlength{\tabcolsep}{2.8pt}
\begin{tabular}{lcccc}
\toprule
Model & Frames & Mean & Longest & Window \\
\midrule
LLaVA-Video-7B-Qwen2 & 32 & 6,997 & 7,005 & 32,768 \\
\twoline{LLaVA-Video-7B-}{Qwen2-Video-Only} & 32 & 6,101 & 6,109 & 32,768 \\
LLaVA-NeXT-Video-7B & 10--32 & 3,913 & 4,657 & 4,096 \\
LLaVA-NeXT-Video-7B-DPO & 10--32 & 3,913 & 4,657 & 4,096 \\
LLaVA-NeXT-Video-32B-Qwen & 10--32 & 4,562 & 5,435 & 32,768 \\
LLaVA-OneVision-7B & 32 & 6,288 & 6,288 & 32,768 \\
VideoLLaMA2-7B & 8 & 986 & 986 & 32,768 \\
ShareGPT4Video-8B & 16 & 2,416 & 3,037 & 8,192 \\
Qwen2.5-VL-7B & 20--32 & 5,191 & 6,652 & 128,000 \\
Qwen3-VL-8B & 20--32 & 4,178 & 5,278 & 262,144 \\
InternVL3.5-8B & 32 & 8,491 & 8,491 & 40,960 \\
MiniCPM-V-2.6 & 10--32 & 4,645 & 6,426 & 32,768 \\
Molmo2-8B & 22--32 & 2,802 & 2,859 & 36,864 \\
\bottomrule
\end{tabular}
\end{table}

\section{Greedy Decoding in Two Precisions}\label{app:precision}
\begin{table}[!t]
\centering
\caption{Greedy decoding in two precisions.}
\label{tab:precision}
\footnotesize
\compacttable
\setlength{\tabcolsep}{2.3pt}
\begin{tabular}{llccccc}
\toprule
Model & Precision & Loop & Cap & Restated & Words & Distinct \\
\midrule
\multirow{2}{*}{\twoline{LLaVA-Video-7B-}{Qwen2}} & bfloat16 & 4 & 0 & 4.0 & 151 & 84 \\
 & float16 & 4 & 0 & 3.8 & 149 & 84 \\
\midrule
\multirow{2}{*}{\twoline{LLaVA-NeXT-}{Video-7B}} & bfloat16 & 6 & 4 & 16.0 & 200 & 85 \\
 & float16 & 5 & 4 & 15.7 & 201 & 84 \\
\midrule
\multirow{2}{*}{\twoline{LLaVA-NeXT-}{Video-7B-DPO}} & bfloat16 & 0.4 & 0 & 0.4 & 181 & 98 \\
 & float16 & 0.3 & 0 & 0.4 & 183 & 99 \\
\midrule
\multirow{2}{*}{\twoline{LLaVA-NeXT-}{Video-32B-Qwen}} & bfloat16 & 3 & 0.2 & 3.9 & 149 & 85 \\
 & float16 & 3 & 0.2 & 4.1 & 150 & 85 \\
\midrule
\multirow{2}{*}{\twoline{LLaVA-}{OneVision-7B}} & bfloat16 & 59 & 10 & 44.9 & 296 & 81 \\
 & float16 & 61 & 9 & 45.3 & 298 & 81 \\
\midrule
\multirow{2}{*}{VideoLLaMA2-7B} & bfloat16 & 1 & 0.6 & 6.4 & 107 & 57 \\
 & float16 & 1 & 0.5 & 6.1 & 103 & 57 \\
\midrule
\multirow{2}{*}{ShareGPT4Video-8B} & bfloat16 & 42 & 7 & 27.6 & 361 & 122 \\
 & float16 & 42 & 7 & 27.8 & 364 & 122 \\
\midrule
\multirow{2}{*}{Qwen2.5-VL-7B} & bfloat16 & 1 & 0 & 0.6 & 173 & 97 \\
 & float16 & 1 & 0 & 0.8 & 177 & 99 \\
\midrule
\multirow{2}{*}{Qwen3-VL-8B} & bfloat16 & 0.6 & 0.4 & 0.9 & 242 & 134 \\
 & float16 & 0.5 & 0.3 & 0.7 & 239 & 134 \\
\midrule
\multirow{2}{*}{Molmo2-8B} & bfloat16 & 24 & 6 & 16.6 & 372 & 132 \\
 & float32 & 22 & 6 & 16.1 & 364 & 130 \\
\bottomrule
\end{tabular}
\end{table}

\Cref{tab:precision} compares greedy decoding in bfloat16 with float16, and with float32 for Molmo2, under the setting of the main experiments, so its bfloat16 rows are the greedy rows of \cref{tab:main} in the main text. No response contains a nonfinite logit, and none is empty, short, or garbled. Only 3\%--19\% of the responses of a model are identical in its two precisions, yet no rate differs by more than 2\% between them, and the mean length of the responses of a model changes by at most 8 words.

\section{Qualitative Examples}\label{app:examples}
We provide outputs of two models under contract faults and four models under the four decoding methods. Each figure shows 16 frames sampled uniformly from the video for display, which need not be the frames that the model receives, followed by one box per output. Following VideoSTF~\cite{cao2026videostf}, words that belong to a phrase of six words occurring at least twice in the same output are colored, with one color per repeated phrase. Boxes of outputs that contain a verbatim loop of at least 12 words are orange and the others are green. Long outputs are shortened and the label of each box gives the full length. A loop that begins late is shown from its start after the opening of the response.

\begin{figure*}[!t]
\centering
\includegraphics[width=0.82\textwidth]{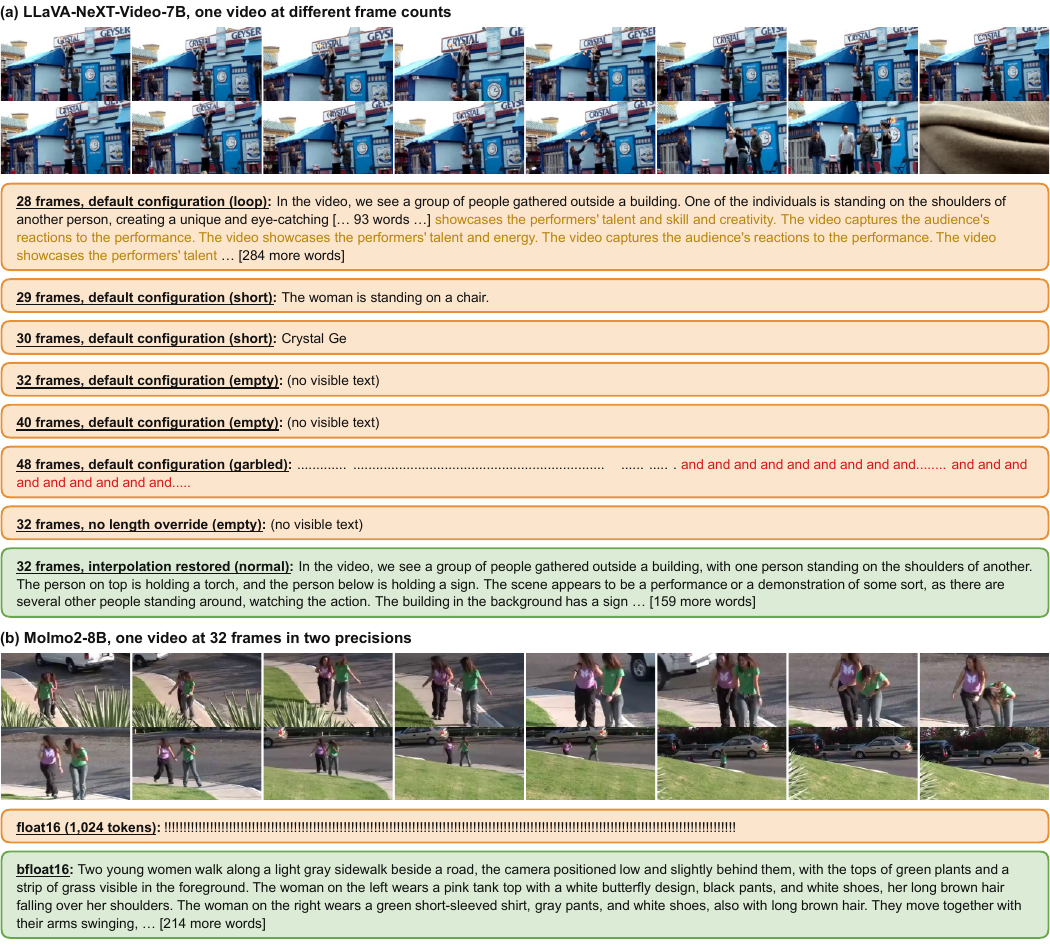}
\caption{Contract faults in the outputs of LLaVA-NeXT-Video-7B and Molmo2-8B.}
\label{fig:ex_contract}
\end{figure*}

\noindent\textbf{Contract Faults.} \Cref{fig:ex_contract}(a) shows LLaVA-NeXT-Video-7B on one video at the frame counts of \cref{fig:overflow} in the main text. At 28 frames the response crosses position 4,096 while it is being decoded and falls into a loop that keeps praising the performers. From 29 to 40 frames the input sequence itself overflows, and the response is a single short sentence, a fragment cut off in the middle of a word, or nothing at all. At 48 frames, it decays into dots and a run of repeated conjunctions. Switching off the length override also leaves the response empty, whereas restoring the intended interpolation gives a normal description of the same video. \Cref{fig:ex_contract}(b) shows that Molmo2 in float16 emits 1,024 exclamation marks for a video that it describes normally in bfloat16, the precision of our main experiments.

\begin{figure*}[!t]
\centering
\includegraphics[width=0.82\textwidth]{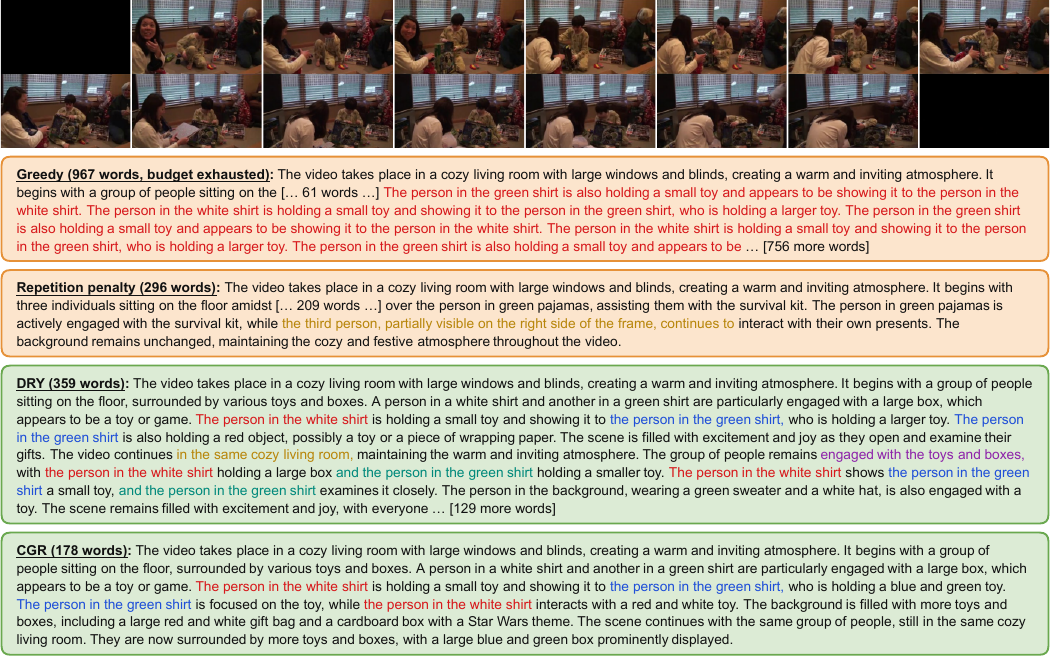}
\caption{LLaVA-OneVision-7B on one video under the four decoding methods.}
\label{fig:ex_onevision}
\end{figure*}

\begin{figure*}[!t]
\centering
\includegraphics[width=0.82\textwidth]{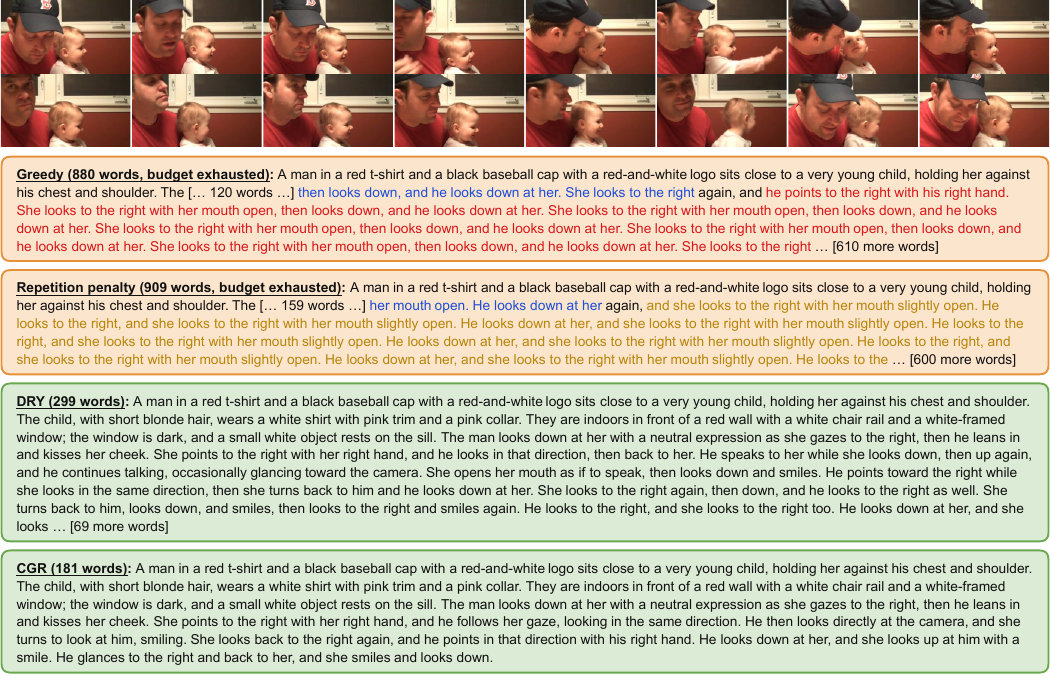}
\caption{Molmo2-8B on one video under the four decoding methods.}
\label{fig:ex_molmo2}
\end{figure*}

\begin{figure*}[!t]
\centering
\includegraphics[width=0.82\textwidth]{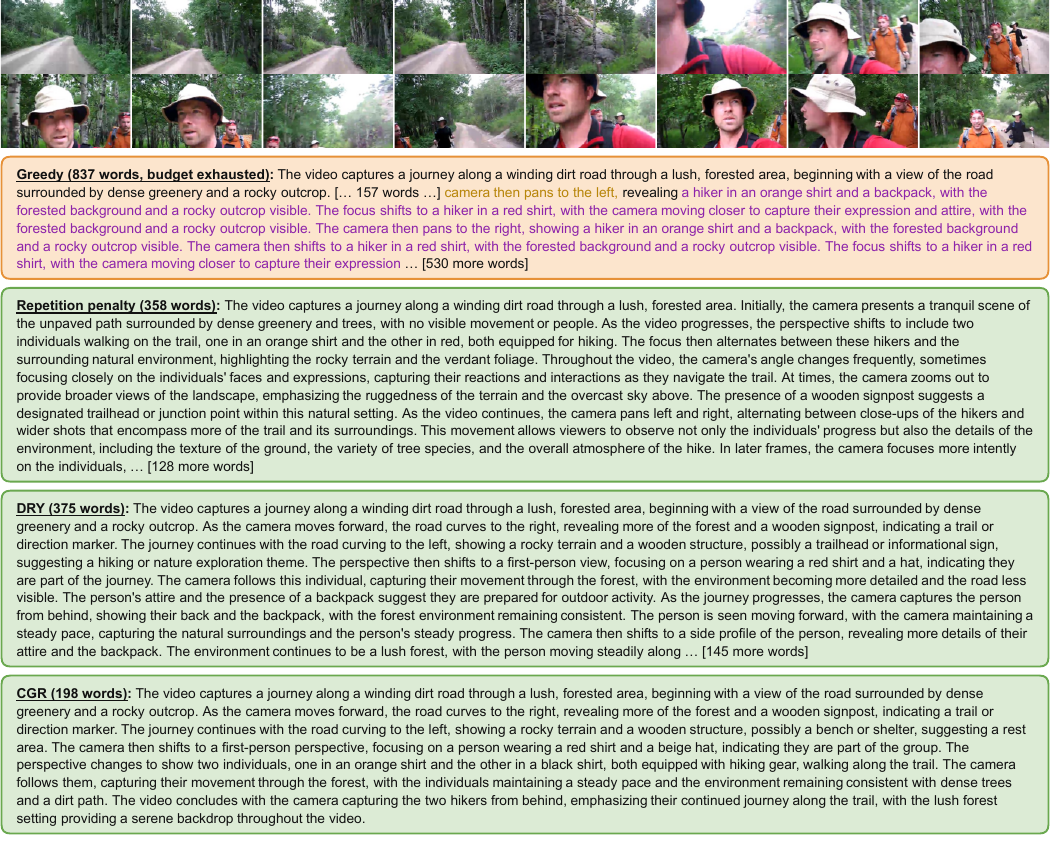}
\caption{ShareGPT4Video-8B on one video under the four decoding methods.}
\label{fig:ex_sharegpt4video}
\end{figure*}

\begin{figure*}[!t]
\centering
\includegraphics[width=0.82\textwidth]{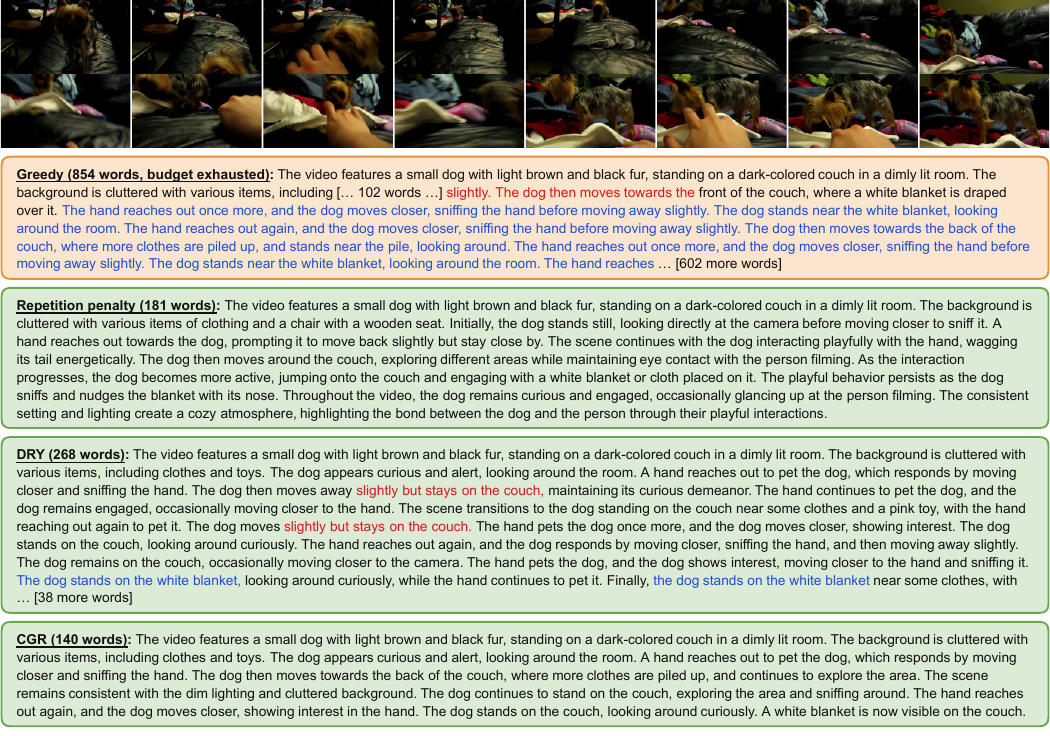}
\caption{LLaVA-Video-7B-Qwen2-Video-Only on one video under the four decoding methods.}
\label{fig:ex_videoonly}
\end{figure*}

\noindent\textbf{Intrinsic Loops.} \Cref{fig:ex_onevision,fig:ex_molmo2,fig:ex_sharegpt4video,fig:ex_videoonly} compare the four decoding methods on videos where greedy decoding loops until the token budget is exhausted. Greedy decoding copies whole sentences, and every copy returns to content that the response has already described, such as the person in the white shirt who shows a toy in \cref{fig:ex_onevision}. The repetition penalty breaks most of these loops by rewording, but on Molmo2 it loops as badly as greedy decoding, alternating between the child looking to the right and the man looking down at her for 909 words, and on LLaVA-OneVision it still copies a span of 14 words. DRY removes the verbatim loops but keeps restating, so that its descriptions for Molmo2 and the Video-Only variant return several times to the same gestures and positions in new words. CGR gives the shortest description in each of the four examples, between 140 and 198 words. Short restatements remain, such as the dog that stands on the couch twice in \cref{fig:ex_videoonly}, but none of them grows into a verbatim loop of at least 12 words.

\end{document}